\documentclass[10pt,twocolumn,letterpaper]{article}

\usepackage[pagenumbers]{cvpr}      

\usepackage{xspace}
\usepackage{anyfontsize}
\usepackage[dvipsnames]{xcolor}

\usepackage{amsmath}
\usepackage{amssymb}
\usepackage{amsfonts}       
\usepackage{url}            
\usepackage{booktabs}       
\usepackage{nicefrac}       
\usepackage{microtype}     
\usepackage[ruled,vlined]{algorithm2e}
\usepackage{threeparttable}
\usepackage{makecell}
\usepackage{booktabs}
\usepackage{caption}
\usepackage{wrapfig}
\usepackage{tabularx}
\usepackage{graphicx}
\usepackage{adjustbox}
\usepackage{bm}
\usepackage{tablefootnote}
\usepackage{multirow}
\usepackage{pifont}
\usepackage{array}
\usepackage{subcaption}
\usepackage{booktabs}
\usepackage{varwidth}
\usepackage{nicematrix,tikz}
\usepackage{amsmath}
\usepackage{verbatim}
\usepackage{siunitx}
\usepackage{ulem}

\NiceMatrixOptions
  {
    custom-line = 
     {
       letter = : ,
       command = dashedline , 
       ccommand = cdashedline ,
       tikz = dashed
     }
  }

\newcounter{todos}
\AtEndDocument{\ifnum\value{todos}>0 \PackageWarning{TODOS}{There are \arabic{todos} todos left in this paper! Fix them before submitting the paper!} \fi}

\newif\ifvhtrack \vhtracktrue
\colorlet{vhcolor}{Brown}

\makeatletter
\DeclareRobustCommand\onedot{\futurelet\@let@token\@onedot}
\def\@onedot{\ifx\@let@token.\else.\null\fi\xspace}

\makeatother

\definecolor{vladedit}{cmyk}{0,0.81,1,0.6}

\makeatletter
\renewcommand\paragraph{\@startsection{paragraph}{4}{\z@}{2.15ex \@plus .8ex \@minus .2ex}{-1em}{\normalfont\normalsize\bfseries}}
\makeatother

\usepackage{placeins}
\usepackage{cuted}

\definecolor{cvprblue}{rgb}{0.21,0.49,0.74}
\usepackage{hyperref}
\hypersetup{breaklinks,colorlinks,allcolors=cvprblue}

\title{HieraJEPA: Hierarchical Masked Latent Prediction for \\ Domain-Adaptive Object Detection}

\author{
Shuchen Du\textsuperscript{1} \quad
Vlad Hosu\textsuperscript{2}\thanks{Vlad Hosu and Jiacheng Li contributed equally.} \quad
Jiacheng Li\textsuperscript{1}\footnotemark[1] \quad
Beril Besbinar \textsuperscript{2} \quad
Feiran Li\textsuperscript{1} \quad
Daisuke Iso\textsuperscript{1} \\
\textsuperscript{1} Sony Group Corporation \qquad \textsuperscript{2} Sony Europe B.V. \\
{\tt\small \{shuchen.du, hosu.vlad, jiacheng.li, besbinar.beril, feiran.li, daisuke.iso\}@sony.com}
}

\begin{document}
\maketitle
\begin{strip}
    \centering
    \includegraphics[width=\linewidth]{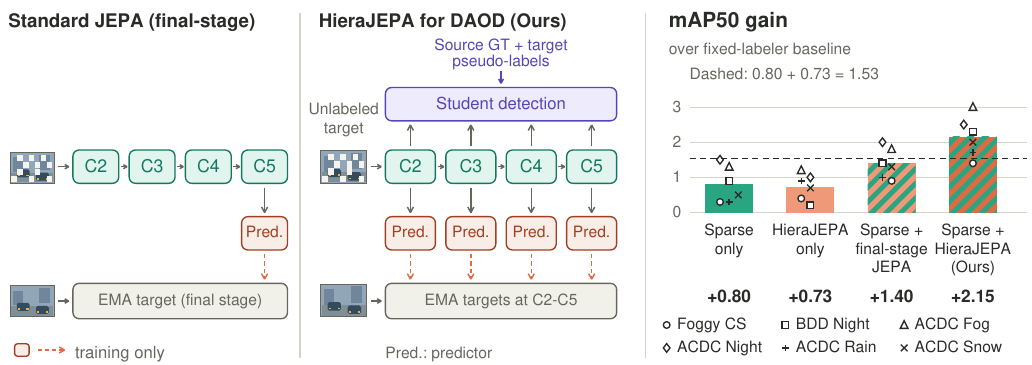}
    \captionsetup{hypcap=false}
    \captionof{figure}{\textbf{HieraJEPA.} Left: final-stage prediction as in I-JEPA~\cite{Assran_2023_CVPR} and CNN-JEPA~\cite{Kalapos_2024_CNNJEPA}, illustrated with ResNet, versus hierarchical prediction integrated with DAOD supervision. Predictors are training-only. Right: mAP$_{50}$ gains over a pseudo-label baseline, averaged across six settings; dots denote individual settings. ``Sparse'' denotes teacher-guided sparse detection consistency; the dashed line indicates the sum of the mean gains from Sparse only and HieraJEPA only (the first two bars).}
    \captionsetup{hypcap=true}
    \label{fig:teaser}
\end{strip}

\begin{abstract}
Domain-adaptive object detection (DAOD) transfers knowledge from labeled source images to an unlabeled target domain. Pseudo-labels and masked task consistency constrain a detector's outputs without explicitly requiring it to predict latent features throughout its feature hierarchy. To complement these constraints, we introduce HieraJEPA, a hierarchical masked latent prediction approach for DAOD. Separate predictors estimate unmasked exponential moving average (EMA) teacher representations from masked target views at four backbone stages with different spatial resolutions. We then complement fixed-labeler supervision with a teacher-guided sparse detection consistency term, jointly supervising context representations at object and feature levels. Across three benchmarks covering six adaptation settings, HieraJEPA achieves a mean average precision (mAP) of 59.8\% on Cityscapes $\to$ Foggy Cityscapes and 52.4\% on BDD100K Day $\to$ Night, and matches or exceeds the strongest compared result in five settings, including three of the four ACDC conditions. Ablations with and without sparse consistency show gains from JEPA. Under matched detection supervision, hierarchical prediction achieves $0.5$--$1.2$ points higher mAP than final-stage prediction across all settings.

\end{abstract}

\section{Introduction}
\label{sec:introduction}

Object detectors trained in clear daytime conditions often degrade under fog, rain, or nighttime illumination, and labeling images for each new condition is expensive. Unsupervised domain-adaptive object detection (DAOD) transfers knowledge from labeled source images to an unlabeled target domain~\cite{Chen_2018_CVPR,Saito_2019_CVPR,8953637,li2022cross,pmlr-v162-chen22b,Lavoie_2025_CVPR}. Its central challenge is to improve robustness to domain shift while preserving category discrimination and localization accuracy. We study three benchmarks: Cityscapes (CS)$\to$Foggy Cityscapes, BDD100K Day$\to$Night, and CS$\to$ACDC. The four ACDC conditions---fog, night, rain, and snow---are separate adaptation settings, giving six settings in total.

Existing approaches address this challenge through feature alignment~\cite{Chen_2018_CVPR,Saito_2019_CVPR,Zhu_2019_CVPR,VS_2021_CVPR,Li_2022_CVPR}, appearance diversification~\cite{Kim_2019_Diversify}, and teacher--student self-training~\cite{8953637,Deng_2021_CVPR,li2022cross,pmlr-v162-chen22b,Deng_2023_CVPR,10204157}. More recent methods exploit pretrained visual foundation models (VFMs) through prompt tuning~\cite{NEURIPS2023_0d18ab3b}, decoupled labelers~\cite{Lavoie_2025_CVPR}, or expert-assisted teachers~\cite{Cui_2026_CVPR}. These methods provide object-level supervision, but categories and boxes do not explicitly require a student to infer missing representations from surrounding context.

Masked learning offers complementary supervision. MIC~\cite{10203852} and SOCCER~\cite{cui2024stochastic} encourage task-level context consistency; MRT~\cite{Zhao_2023_MRT} masks multi-scale features, reconstructs the last-level feature map, and uses selective retraining. MRM~\cite{Zhou_2026_MRM} and MaskTwins~\cite{Wang_2025_MaskTwins} further explore masked representations for domain-adaptive segmentation. For detection, categories and boxes leave an opportunity for additional supervision: learning to infer missing feature representations from visible context. Joint-embedding predictive architectures (JEPAs)~\cite{Assran_2023_CVPR} provide this mechanism by predicting latent targets rather than pixels. A convolutional detector represents a scene at multiple spatial resolutions, supporting both semantic discrimination and localization. This motivates extending predictive supervision beyond the deepest features to the backbone hierarchy before the feature pyramid network (FPN). Figure~\ref{fig:teaser} contrasts final-stage JEPA with hierarchical prediction integrated into DAOD and summarizes the gains of latent prediction, sparse detection consistency, and their combinations.

We introduce \textbf{HieraJEPA}, which integrates hierarchical masked latent prediction into DAOD. As illustrated in Figure~\ref{fig:framework}, we utilize a sparse context backbone that shares the student's parameters to process masked target views. Then, we apply dedicated predictors at stages $C_2$--$C_5$ to estimate the corresponding unmasked exponential moving average (EMA) teacher features at their original spatial resolutions. Unlike masked task consistency or final-stage reconstruction, this objective directly supervises latent prediction throughout the pre-FPN hierarchy. We also feed the same context features to the student's detection neck and heads for EMA-teacher-guided sparse consistency, before the JEPA predictors. Sparse consistency and hierarchical latent prediction jointly constrain the shared context representations at object and feature levels. Their combination yields gains beyond the sum of their standalone improvements on average across the evaluated settings.

Across these benchmarks, HieraJEPA achieves a mean average precision (mAP) of $59.8\%$ on Cityscapes $\to$ Foggy Cityscapes and $52.4\%$ on BDD100K Day $\to$ Night, and matches or exceeds the strongest compared result in five settings, including three of the four ACDC conditions. Controlled ablations then isolate the contribution of latent prediction. JEPA improves all settings both with and without sparse consistency. With detection supervision and the sparse branch held fixed, extending final-stage JEPA ($C_5$-only) to hierarchical prediction at $C_2$--$C_5$ yields a further $0.5$--$1.2$ points (Table~\ref{tab:component_ablation}, D versus E).

Our contributions are threefold:
\begin{itemize}
    \item We introduce hierarchical masked latent prediction for DAOD, supervising four pre-FPN backbone stages at their original spatial resolutions.
    \item We integrate hierarchical latent prediction and teacher-guided sparse consistency through a shared context backbone, complementing fixed-labeler supervision at feature and object levels. Their combination yields synergistic gains on average across the evaluated settings.
    \item We demonstrate strong results and consistent gains over both no-JEPA and final-stage JEPA variants across all settings, with the same detection supervision and sparse branch.
\end{itemize}

\section{Related Work}
\label{sec:related_work}

\paragraph{Domain-adaptive object detection.}
DA-Faster~\cite{Chen_2018_CVPR} aligns image- and instance-level features; later methods introduce selective alignment, category-aware adaptation, and semantic correspondence~\cite{Zhu_2019_CVPR,VS_2021_CVPR,Li_2022_CVPR}. PAGen~\cite{Du_2025_PAGen} keeps the phase of each source image, adapts its amplitude toward the target domain under phase guidance, and aligns the backbone features of the source and adapted images at every stage. Teacher--student approaches improve pseudo-label supervision through unbiased training, uncertainty modeling, and coordinated classification and localization~\cite{Deng_2021_CVPR,pmlr-v162-chen22b,Deng_2023_CVPR}. DINO Teacher~\cite{Lavoie_2025_CVPR} separates a large pretrained labeler from student learning, while ETS~\cite{Cui_2026_CVPR} combines foundation-model and domain-specific teacher knowledge. We similarly separate supervision capacity from the deployed detector, and complement pseudo-labels with hierarchical latent prediction.

\paragraph{Masked learning for adaptation.}
MIC~\cite{10203852} supervises masked-image predictions with complete-image pseudo-labels, and SOCCER~\cite{cui2024stochastic} studies stochastic context consistency. MRT~\cite{Zhao_2023_MRT} masks multi-scale features, reconstructs the last-level feature map, and uses selective retraining. For segmentation, MRM~\cite{Zhou_2026_MRM} applies its decoder to reconstructed latent features, while MaskTwins~\cite{Wang_2025_MaskTwins} uses complementary masks. HieraJEPA predicts corresponding EMA targets with separate convolutional-stage predictors. Its sparse detection path uses features before these predictors, allowing us to isolate the benefit of latent prediction while retaining detection-level consistency.

\paragraph{Joint-embedding predictive architectures.}
I-JEPA~\cite{Assran_2023_CVPR} learns through masked embedding prediction with an EMA target encoder. DMT-JEPA~\cite{Mo_2024_DMTJEPA} develops target construction, while C-JEPA~\cite{Mo_2024_CJEPA} and LeJEPA~\cite{Balestriero_2025_LeJEPA} develop regularization. MC-JEPA~\cite{Bardes_2023_MCJEPA}, V-JEPA~\cite{Bardes_2024_VJEPA}, and V-JEPA 2~\cite{Assran_2025_VJEPA2} extend predictive learning to motion, video, and planning. This context-to-target prediction mechanism provides supervision for inferring missing representations without requiring pixel reconstruction. We use it to complement object-level constraints during adaptation, extending latent prediction to the spatial resolutions used by a convolutional detector.

\paragraph{Prediction across feature hierarchies.}
SparK~\cite{Tian_2023_SparK} combines sparse encoding with hierarchical decoding. CNN-JEPA~\cite{Kalapos_2024_CNNJEPA} adapts latent prediction to convolutional networks using final-stage features; its subsequent study evaluates transfer to segmentation~\cite{Kalapos_2026_CVIU}. V-JEPA 2.1~\cite{MurLabadia_2026_VJEPA21} fuses features from three intermediate encoder layers and the final layer, then predicts the corresponding teacher representations with prediction and context losses applied at all four levels. Hermosilla et al.~\cite{Hermosilla_2025_MSM} predict EMA features at multiple levels with cross-level decoding for 3D scene understanding; MGD~\cite{Yang_2022_MGD} reconstructs teacher features at detector-neck levels; iTPN~\cite{Tian_2023_iTPN} predicts intermediate targets from a fused pyramid. LocalMIM~\cite{Wang_2023_LocalMIM} supervises individual stages with HOG or pixel targets. HieraJEPA uses stage-specific predictors on $C_2$--$C_5$ features at their native spatial resolutions, without cross-stage fusion before prediction, and jointly optimizes latent prediction and sparse detection consistency on unlabeled target images for DAOD.

\section{Method}
\label{sec:method}

\begin{figure*}[!t]
    \centering
    \includegraphics[width=0.91\textwidth]{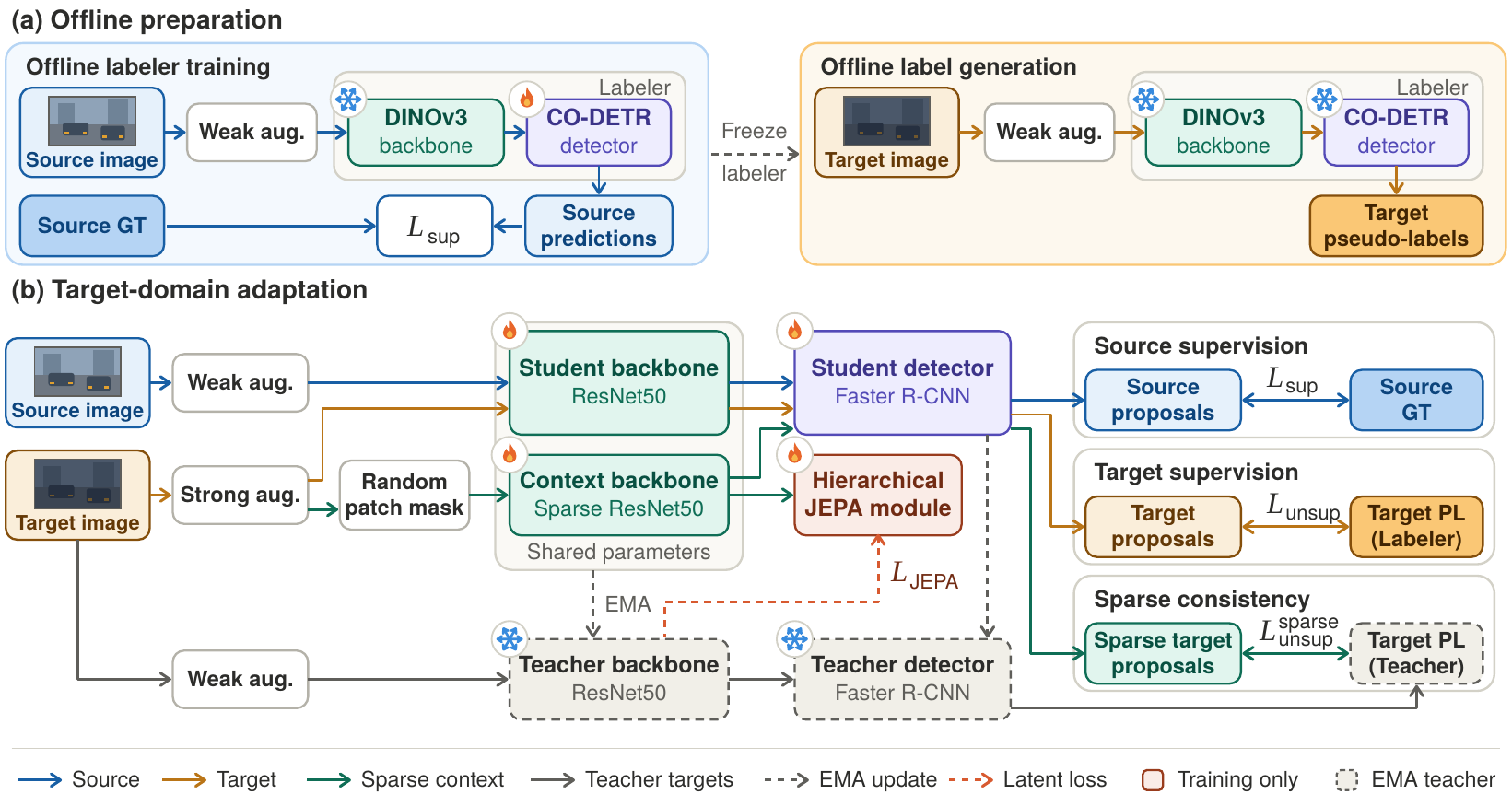}
    \caption{\textbf{Overview of HieraJEPA.} (a) Source training with frozen DINOv3, followed by offline pseudo-label generation with the frozen labeler. (b) Adaptation combines source/labeler supervision, teacher-guided sparse detection, and hierarchical JEPA. Densified context features feed detection heads and JEPA predictors; the EMA teacher supplies pseudo-labels and stop-gradient features. Flames indicate gradient updates; snowflakes indicate no gradient updates. The teacher is updated by EMA. PL: pseudo-label.}
    \label{fig:framework}
\end{figure*}

\subsection{Overview}
We consider unsupervised domain-adaptive object detection with a labeled source dataset $\mathcal{D}_s=\{(x_i^s,y_i^s)\}_{i=1}^{N_s}$ and an unlabeled target dataset $\mathcal{D}_t=\{x_j^t\}_{j=1}^{N_t}$, where $N_s$ and $N_t$ are the dataset sizes. Superscripts $s$ and $t$ denote source and target domains, respectively. We omit sample and batch indices below for clarity. Each annotation $y_i^s$ contains object categories and bounding boxes. Our goal is to adapt a compact detector to the target domain using labeled source images and unlabeled target images.

Figure~\ref{fig:framework} summarizes offline preparation (a) and target-domain adaptation (b). The framework comprises a student detector $D_\theta$, a fixed pseudo-labeler $T_\phi$, and an EMA teacher $D_{\bar\theta}$, with parameters $\theta$, $\phi$, and $\bar\theta$, respectively. The student uses Faster R-CNN~\cite{NIPS2015_14bfa6bb}/ResNet-50~\cite{He_2016_CVPR} with an FPN neck~\cite{Lin_2017_FPN}; the heterogeneous labeler uses CO-DETR~\cite{zong2023detrs}/DINOv3~\cite{simeoni2025dinov3}. Both are source-trained before adaptation. During labeler training, DINOv3 remains frozen while the other detection components are optimized. We then freeze the entire labeler and generate target pseudo-labels offline (Figure~\ref{fig:framework}a). The independent labeler provides high-capacity target supervision without following student updates~\cite{Lavoie_2025_CVPR}. The EMA teacher is initialized from the student and supplies both detection pseudo-labels and backbone features, serving as JEPA's target encoder.

The context backbone shares student parameters and processes masked target views. Its densified features feed the student's detection neck and heads for sparse consistency, and separate JEPA predictors for hierarchical latent prediction. Ordinary detection uses source images and strongly augmented target images without this additional patch mask.

\subsection{Pseudo-label Generation}
\label{sec:method_detection}
For a target image $x^t$, we use boxes, categories, and confidence scores generated offline by the frozen labeler. We retain predictions above a threshold $\tau$:
\begin{equation}
    \hat y^t=\{(b_k,c_k)\mid (b_k,c_k,s_k)\in T_\phi(x^t),\ s_k\geq\tau\}.
    \label{eq:pseudo_labels}
\end{equation}
Here $k$ indexes the labeler's candidate detections; $b_k$, $c_k$, and $s_k$ denote the bounding box, category, and confidence score, respectively. The threshold $\tau$ controls which predictions are retained, and $\hat y^t$ is the resulting pseudo-label set. Let $\tilde x^t=\mathcal{A}(x^t)$ denote the strongly augmented target view. The augmentation $\mathcal{A}$ preserves spatial coordinates, allowing the same pseudo-boxes to supervise $\tilde x^t$; see the supplementary Training Details (\emph{Augmentation and masking}) for the augmentation components.

\subsection{Hierarchical Context Prediction}
\label{sec:method_context}
\paragraph{Shared sparse context backbone.}
Using patch-wise masking inspired by SparK~\cite{Tian_2023_SparK}, we sample a binary visibility mask $M$ on a grid matching the spatial resolution of the deepest backbone stage, $C_5$. We uniformly sample a fraction $r$ of the grid positions to mask. The binary mask $M$ assigns zero to masked positions and one to visible positions. The mask is generated before feature extraction and expanded to the padded input resolution using repeat-interleave along both spatial dimensions. The resulting image-resolution mask, $M^{\mathrm{img}}$, defines the context input
\begin{equation}
    x^{\mathrm{ctx}}=\tilde x^t\odot M^{\mathrm{img}}.
\end{equation}
Here $\odot$ denotes element-wise multiplication, with the mask broadcast across image channels; the superscripts $\mathrm{img}$ and $\mathrm{ctx}$ indicate image resolution and the context view, respectively. Following sparse convolutional masked modeling~\cite{Tian_2023_SparK,Kalapos_2024_CNNJEPA}, the context backbone shares the student's backbone parameters and uses sparse-mode operations that suppress inactive spatial positions. The student detection branch and teacher backbone use standard convolution operations.

We extract context features $h_\ell$ at stages $\ell\in\{2,3,4,5\}$, corresponding to $C_2$--$C_5$. We write $h_\ell\in\mathbb{R}^{d_\ell\times H_\ell\times W_\ell}$, where $d_\ell$ is the channel dimension and $H_\ell,W_\ell$ are the spatial dimensions at stage $\ell$. The same $C_5$-resolution mask $M$ is expanded by repeat-interleave to each stage resolution to obtain $M_\ell\in\{0,1\}^{H_\ell\times W_\ell}$, so all levels share the same spatial visibility pattern.

\begin{figure*}[!t]
    \centering
    \includegraphics[width=0.94\textwidth]{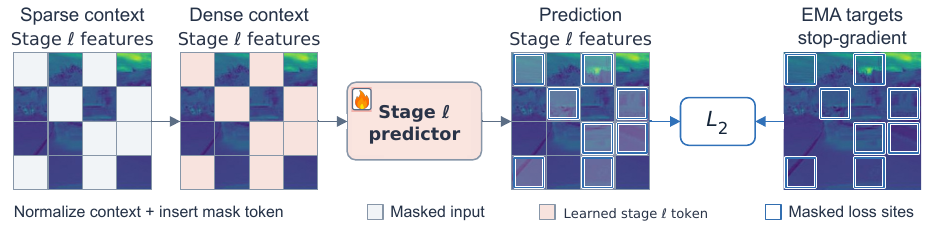}
    \caption{Stage-wise prediction in HieraJEPA. Normalized sparse features are densified with learned stage-specific mask tokens. Each predictor estimates stop-gradient EMA features; normalized squared $L_2$ loss is averaged over masked locations. The operation is applied independently at $C_2$--$C_5$. The illustrated features are extracted from images in the ACDC~\cite{Sakaridis_2021_ICCV} dataset.}
    \label{fig:jepa_stage}
\end{figure*}

\paragraph{Hierarchical JEPA module.}
Figure~\ref{fig:jepa_stage} illustrates latent prediction at one stage; the hierarchical JEPA module applies this process independently at $C_2$--$C_5$. At each level, we normalize active context features with a sparse normalization layer $N_\ell$ and fill inactive positions with a learned, level-specific mask token $e_\ell$:
\begin{equation}
    u_\ell=M_\ell\odot N_\ell(h_\ell)
    +(1-M_\ell)\odot e_\ell.
    \label{eq:densify}
\end{equation}
The mask is broadcast across channels, and $e_\ell\in\mathbb{R}^{d_\ell}$ is broadcast across spatial positions. The resulting $u_\ell$ is a dense feature map. At stages $C_2$--$C_4$, we apply a separate channel-preserving $3\times3$ standard convolution to obtain $v_\ell$. At $C_5$, we use the densified features directly, so $v_5=u_5$. The collection $(v_2,v_3,v_4,v_5)$ corresponds to the pre-predictor context features supplied to the detection neck. A dedicated JEPA predictor $q_\ell$ produces
\begin{equation}
    \hat z_\ell=q_\ell(v_\ell).
    \label{eq:prediction}
\end{equation}
The heads use standard convolutions and produce predictions $\hat z_\ell\in\mathbb{R}^{d_\ell\times H_\ell\times W_\ell}$, matching the target features in resolution and channel dimension. Layer configurations are provided in the supplementary Training Details (\emph{Predictor architecture}).

Predicting each pre-FPN stage separately supervises its representations at their original spatial resolution before cross-scale fusion, while the shared backbone couples learning across stages.

\subsection{Teacher-Guided Sparse Consistency}
\label{sec:masked_detection}

Inspired by the task-level consistency principle of MIC~\cite{10203852}, we integrate a teacher-guided sparse consistency term to supervise detection from masked context using predictions from an unmasked view. Here the supervision comes from the EMA detector, independently of the fixed labeler's pseudo-labels:
\begin{equation}
    \hat y^{t,\mathrm{EMA}}=\{(b_k,c_k)\mid
    (b_k,c_k,s_k)\in D_{\bar\theta}(x^t),\ s_k\geq\tau_{\mathrm{EMA}}\}.
    \label{eq:ema_pseudo_labels}
\end{equation}
Here $k$ indexes EMA-teacher detections, and $\tau_{\mathrm{EMA}}$ is their confidence threshold. These detections are computed without gradients. Let $G_\theta$ denote the student's neck, region proposal network, and region-of-interest head, reused from the ordinary detection path. The sparse consistency objective is
\begin{equation}
    \mathcal{L}_{\mathrm{unsup}}^{\mathrm{sparse}}=
    \mathcal{L}_{\mathrm{det}}\!\left(
    G_\theta(v_2,v_3,v_4,v_5),\hat y^{t,\mathrm{EMA}}\right).
    \label{eq:masked_detection}
\end{equation}
The superscript $\mathrm{sparse}$ denotes the masked context path. Standard proposal assignment matches student proposals to EMA pseudo-boxes. This loss updates the context backbone, densification layers, and detection neck and heads, bypassing the JEPA predictors.

\begin{table*}[!t]
  \caption{Cityscapes $\to$ Foggy Cityscapes. Per-class average precision (AP) and mAP at intersection over union (IoU) $0.5$ (\%). DA-Faster, DICN, and REACT results are as reported in DINO Teacher (DT)~\cite{Lavoie_2025_CVPR}; NSA-UDA results are as reported in SEEN-DA~\cite{Li_2025_CVPR}. $\ddagger$ denotes evaluation only at fog density $0.02$.
  The best and second-best adaptation results in each column (excluding baseline, labeler, and oracle) are
  \textbf{bold} and \underline{underlined}, respectively.}
  \label{tab:cs2foggy}
  \centering
  \begin{adjustbox}{max width=\linewidth}
  \begin{tabular}{llccccccccc}
    \toprule
    Method & Venue & Person & Rider & Car & Truck & Bus & Train & Motor & Bicycle & mAP \\
    \midrule
    Baseline (source only)
    & -- & 56.5 & 57.1 & 68.7 & 33.5 & 47.5 & 15 & 40.2 & 58.4 & 47.1 \\
    Oracle (source + target)
    & -- & 66.7 & 68.1 & 79.1 & 47.2 & 66.7 & 52.8 & 51.3 & 65.5 & 62.2 \\
    \midrule
    Labeler (CoDETR + DINOv3)
    & -- & 70.6 & 72.9 & 82.4 & 58.5 & 79.9 & 68.3 & 63.4 & 70.2 & 70.8 \\
    \midrule
    DA-Faster~\cite{Chen_2018_CVPR} & CVPR'18 & 29.2 & 40.4 & 43.4 & 19.7 & 38.3 & 28.5 & 23.7 & 32.7 & 32.0 \\
    NLTE~\cite{Liu_2022_CVPR} & CVPR'22 & 43.1 & 50.7 & 58.7 & 33.6 & 56.7 & 42.7 & 33.7 & 43.3 & 45.4 \\
    AT~\cite{li2022cross} & CVPR'22 & 45.5 & 55.1 & 64.2 & 35.0 & 56.3 & 54.3 & 38.5 & 51.9 & 50.9 \\
    PT~\cite{pmlr-v162-chen22b} & ICML'22 & 43.2 & 52.4 & 63.4 & 33.4 & 56.6 & 37.8 & 41.3 & 48.7 & 47.1 \\
    DICN~\cite{9935311} & TPAMI'23 & 47.3 & 57.4 & 64.0 & 22.7 & 45.6 & 29.6 & 38.6 & 47.4 & 44.1 \\
    CMT~\cite{10204157} & CVPR'23 & 47.0 & 55.7 & 64.5 & 39.4 & 63.2 & 51.9 & 40.3 & 53.1 & 51.9 \\
    MIC~\cite{10203852} & CVPR'23 & 50.9 & 55.3 & 67.0 & 33.9 & 52.4 & 33.7 & 40.6 & 47.5 & 47.6 \\
    NSA-UDA~\cite{10376923} & ICCV'23 & 50.3 & 60.1 & 67.7 & 37.4 & 57.4 & 46.9 & 47.3 & 54.3 & 52.7 \\
    DA-Pro~\cite{NEURIPS2023_0d18ab3b} & NeurIPS'23 & 55.4 & 62.9 & 70.9 & 40.3 & 63.4 & 54.0 & 42.3 & 58.0 & 55.9 \\
    CAT$^\ddagger$~\cite{10658175} & CVPR'24 & 44.6 & 57.1 & 63.7 & 40.8 & 66.0 & 49.7 & 44.9 & 53.0 & 52.5 \\
    DSD-DA$^\ddagger$~\cite{pmlr-v235-feng24d} & ICML'24 & 49.0 & 59.6 & 65.3 & 35.7 & 61.0 & 46.5 & 43.9 & 57.3 & 52.3 \\
    REACT~\cite{10552660} & TIP'24 & 51.4 & 57.9 & 67.4 & 37.7 & 58.4 & 52.8 & 44.6 & 54.6 & 53.1 \\
    DT~\cite{Lavoie_2025_CVPR} & CVPR'25 & 48.5 & 60.0 & 65.4 & \textbf{47.2} & \underline{66.5} & 52.9 & 46.2 & 56.7 & 55.4 \\
    SEEN-DA~\cite{Li_2025_CVPR} & CVPR'25 & 58.5 & 64.5 & 71.7 & 42.0 & 61.2 & \underline{54.8} & 47.1 & 59.9 & 57.5 \\
    PAGen~\cite{Du_2025_PAGen} & arXiv'25 & \textbf{63.7} & \underline{65.5} & \textbf{74.3} & \underline{46.1} & 63.9 & 49.9 & \underline{50.8} & \underline{64.3} & \textbf{59.8} \\
    ETS~\cite{Cui_2026_CVPR} & CVPR'26 & 49.0 & 61.8 & 65.8 & 41.7 & \textbf{69.9} & \textbf{56.8} & 46.7 & 57.7 & 56.2 \\
    SLE-T (DINOv2-L)~\cite{Zhang_2026_SLET} & arXiv'26 & 56.7 & 64.5 & 69.8 & 43.6 & 62.3 & 53.7 & \textbf{51.1} & 59.3 & \underline{57.6} \\
    \midrule
    HieraJEPA (Ours) & -- & \underline{62.9} & \textbf{67.6} & \underline{72.8} & 43 & 63.7 & 53.1 & \underline{50.8} & \textbf{64.8} & \textbf{59.8} \\
    \bottomrule
  \end{tabular}
  \end{adjustbox}
\end{table*}

\begin{table*}[!t]
  \caption{BDD100K Day $\to$ Night. Per-class AP and mAP at IoU $0.5$ (\%) on 3,929 nighttime validation images. SADA, MIC, 2PCNet, CoS, SOCCER, and ISP-Teacher results are as reported in DeT~\cite{Cui_2025_ICCV}, Table~1. HieraJEPA reports ten-class mAP; train AP is omitted from the per-class display.
  The best and second-best reported adaptation results in each column (excluding baseline, labeler, and oracle) are
  \textbf{bold} and \underline{underlined}, respectively.}
  \label{tab:d2n}
  \centering
  \begin{adjustbox}{max width=\linewidth}
  \begin{tabular}{llcccccccccc}
    \toprule
    Method & Venue & Person & Rider & Car & Truck & Bus
    & Motorcycle & Bicycle & T-light & T-sign & mAP \\
    \midrule
    Baseline (source only)
    & -- & 58.5 & 32 & 71.2 & 43.4 & 45 & 41.4 & 46.5 & 52.8 & 65.9 & 45.7 \\
    Oracle (source + target)
    & -- & 64 & 38.5 & 79.4 & 52.3 & 52.1 & 49.2 & 49.2 & 64.3 & 72.7 & 58 \\
    \midrule
    Labeler (CoDETR + DINOv3)
    & -- & 70.8 & 50.5 & 79.8 & 65.5 & 65.3 & 56.4 & 60 & 61.8 & 76.4 & 58.9 \\
    \midrule
    SADA~\cite{Chen_2021_SADA} & IJCV'21 & 46.2 & 25.1 & 64.2 & 35.8 & 33.9 & 18.4 & 25.6 & 45.7 & 60.0 & 39.4 \\
    MIC~\cite{10203852} & CVPR'23 & 46.4 & 21.8 & 64.8 & 35.6 & 35.8 & 17.3 & 28.7 & 47.4 & 60.9 & 39.8 \\
    2PCNet~\cite{Kennerley_2023_CVPR} & CVPR'23 & 50.2 & 30.0 & 68.6 & 50.3 & 50.0 & 31.1 & 41.0 & 43.7 & 63.7 & 47.6 \\
    CoS~\cite{Yuan_2024_CoS} & ICME'24 & 50.8 & 32.3 & 69.1 & 50.3 & 47.9 & 35.9 & 39.6 & 45.0 & 64.3 & 48.4 \\
    SOCCER~\cite{cui2024stochastic} & MM'24 & 48.5 & 27.9 & 70.4 & 43.0 & 39.8 & 26.4 & 32.7 & 43.0 & 64.2 & 44.0 \\
    ISP-Teacher~\cite{Zhang_2024_ISPTeacher} & AAAI'24 & 52.5 & 33.2 & 67.7 & \textbf{55.3} & 49.8 & 33.7 & 40.1 & 43.3 & 67.2 & 49.2 \\
    DeT~\cite{Cui_2025_ICCV} & ICCV'25 & 52.8 & 35.7 & 63.2 & \underline{54.8} & \underline{50.2} & \textbf{45.7} & 46.0 & 45.8 & 68.0 & \underline{50.9} \\
    PAGen~\cite{Du_2025_PAGen} & arXiv'25 & \underline{61.0} & \underline{39.7} & \underline{75.3} & 49.7 & 48.9 & \underline{45.3} & \textbf{48.4} & \underline{57.0} & \underline{70.1} & 49.5 \\
    \midrule
    HieraJEPA (Ours) & -- & \textbf{61.7} & \textbf{42.7} & \textbf{75.5} & 50.8 & \textbf{51.2} & 41.2 & \underline{48.0} & \textbf{60.3} & \textbf{71.3} & \textbf{52.4} \\
    \bottomrule
  \end{tabular}
  \end{adjustbox}
\end{table*}

\subsection{Training Objective}
\label{sec:method_objective}
\paragraph{Detection objectives.}
We use the standard Faster R-CNN detection objective, comprising classification and box-regression losses for the region proposal network and the region-of-interest head. For a source--target training pair, the two detection terms are
\begin{align}
    \mathcal{L}_{\mathrm{sup}} &= \mathcal{L}_{\mathrm{det}}(D_\theta(x^s),y^s), \\
    \mathcal{L}_{\mathrm{unsup}} &= \mathcal{L}_{\mathrm{det}}(D_\theta(\tilde x^t),\hat y^t).
    \label{eq:target_detection}
\end{align}

\paragraph{EMA targets and latent prediction.}
Following the joint-embedding predictive principle~\cite{Assran_2023_CVPR}, we predict feature representations rather than pixels. The teacher backbone receives the target image without the additional strong augmentation or patch mask:
\begin{equation}
    z_\ell=\operatorname{sg}\!\left[f_{\bar\theta}^{\ell}(x^t)\right],
    \label{eq:ema_targets}
\end{equation}
where $f_{\bar\theta}^{\ell}$ is the EMA teacher backbone up to stage $\ell$, $z_\ell\in\mathbb{R}^{d_\ell\times H_\ell\times W_\ell}$ is the corresponding target feature, and $\operatorname{sg}$ denotes stop-gradient. The context and target views share spatial coordinates.

Let $\Omega_\ell=\{1,\ldots,H_\ell\}\times\{1,\ldots,W_\ell\}$ denote the spatial grid at stage $\ell$. For each position $p\in\Omega_\ell$, $z_{\ell,p}$ and $\hat z_{\ell,p}$ are channel vectors and $M_{\ell,p}$ is the visibility indicator. We normalize a channel vector $v$ using $\nu(v)=v/\max(\lVert v\rVert_2,\epsilon)$, where $\lVert\cdot\rVert_2$ is the Euclidean norm and $\epsilon>0$ prevents division by zero. The stage-wise objective is the mean squared Euclidean distance over the masked locations highlighted in Figure~\ref{fig:jepa_stage}:
\begin{equation}
    \mathcal{L}_{\ell}=
    \frac{\sum_{p\in\Omega_\ell} (1-M_{\ell,p})
    \left\lVert\nu(\hat z_{\ell,p})-\nu(z_{\ell,p})\right\rVert_2^2}
    {\max\!\left(1,\sum_{p\in\Omega_\ell}(1-M_{\ell,p})\right)}.
    \label{eq:masked_loss}
\end{equation}
Visible locations provide context; the loss averages over masked positions and sums over channels. We combine stages as
\begin{equation}
    \mathcal{L}_{\mathrm{JEPA}}=\sum_{\ell=2}^{5}w_\ell\mathcal{L}_\ell.
    \label{eq:hierarchical_loss}
\end{equation}
Here $w_\ell\geq0$ weights stage $\ell$. Latent supervision covers masked locations, including those outside accepted pseudo-boxes.

\paragraph{Joint optimization.}
For each source--target pair, the training objective is
\begin{equation}
    \mathcal{L}=\mathcal{L}_{\mathrm{sup}}
    +\lambda_{\mathrm{unsup}}\mathcal{L}_{\mathrm{unsup}}
    +\lambda_{\mathrm{sparse}}\mathcal{L}_{\mathrm{unsup}}^{\mathrm{sparse}}
    +\lambda_{\mathrm{JEPA}}\mathcal{L}_{\mathrm{JEPA}},
    \label{eq:total_loss}
\end{equation}
Here $\lambda_{\mathrm{unsup}}$, $\lambda_{\mathrm{sparse}}$, and $\lambda_{\mathrm{JEPA}}$ weight labeler-supervised target detection, EMA-guided masked detection, and hierarchical JEPA, respectively, relative to source supervision. Neither the fixed labeler nor the EMA teacher receives backpropagated gradients.

Starting from $\bar\theta=\theta$, we update the teacher after each student optimization step:
\begin{equation}
    \bar\theta\leftarrow\mu\bar\theta+(1-\mu)\theta,
    \label{eq:ema_update}
\end{equation}
where $\mu\in[0,1)$ is the EMA decay coefficient. At inference, we use the EMA detector with the student's Faster R-CNN architecture. The pseudo-labeler and all auxiliary prediction modules are discarded, so HieraJEPA adds no inference-time modules to the student detector.

\section{Experiments}
\label{sec:experiments}

\begin{table}[!t]
\caption{Cityscapes $\to$ ACDC. mAP at IoU $0.5$ (\%) for four adverse-condition subsets. The AT row is the reimplementation reported by DINO Teacher~\cite{Lavoie_2025_CVPR}, Table~3. The best and second-best adaptation results (excluding baseline, labeler, and oracle) are \textbf{bold} and \underline{underlined}, respectively.}
\label{tab:cs2acdc}
\centering
\small
\begin{adjustbox}{max width=\linewidth}
  \begin{tabular}{llcccc}
    \toprule
    Method & Venue & Fog & Night & Rain & Snow \\
    \midrule
    Baseline (source only)
    & -- & 64.9 & 34.1 & 37.9 & 56.4 \\
    Oracle (source + target)
    & -- & 71.5 & 48.5 & 45.4 & 63.5 \\
    \midrule
    Labeler (CoDETR + DINOv3)
    & -- & 73.7 & 57.2 & 62.5 & 73.5 \\
    \midrule
    AT~\cite{li2022cross} & CVPR'22 & 62.2 & 29.5 & 37.7 & 55.2 \\
    DT~\cite{Lavoie_2025_CVPR} & CVPR'25 & \underline{68.6} & 36.4 & 39.0 & 56.8 \\
    PAGen~\cite{Du_2025_PAGen} & arXiv'25 & 67.8 & \underline{37.6} & \textbf{43.6} & \underline{58.6} \\
    SLE-T (DINOv2-L)~\cite{Zhang_2026_SLET} & arXiv'26 & 66.0 & 35.2 & 42.9 & 55.7 \\
    \midrule
    HieraJEPA (Ours) & -- & \textbf{70.5} & \textbf{39.7} & \underline{43.3} & \textbf{59.2} \\

    \bottomrule
  \end{tabular}
\end{adjustbox}
\end{table}

\begin{table*}[!t]
\centering
\caption{Component ablation across six settings. Row A is a DT-style fixed-labeler baseline~\cite{Lavoie_2025_CVPR} using our labeler and student. Source and fixed-labeler supervision are retained throughout. Sparse cons.: EMA-teacher-guided detection from densified context features before the JEPA predictors. Rows C--E retain the same context backbone, densification, masking, and detection connection, varying JEPA supervision. Scores are mAP$_{50}$ (\%); bold marks column maxima.}
\label{tab:component_ablation}
\begingroup
\setlength{\tabcolsep}{7pt}
\begin{adjustbox}{max width=\linewidth}
\begin{tabular}{lcccccccc}
\toprule
 & Sparse cons. & JEPA stages & CS$\to$Foggy CS & BDD100K Day$\to$Night & \multicolumn{4}{c}{CS$\to$ACDC} \\
\cmidrule(lr){6-9}
 & $\mathcal{L}_{\mathrm{unsup}}^{\mathrm{sparse}}$ & & & & Fog & Night & Rain & Snow \\
\midrule
A & Off & -- & 58.4 & 50.1 & 67.5 & 37.2 & 41.6 & 57.2 \\
B & Off & $C_2$--$C_5$ & 58.8 & 50.3 & 68.7 & 38.2 & 42.5 & 57.9 \\
C & On  & -- & 58.7 & 51.0 & 68.8 & 38.7 & 41.9 & 57.7 \\
D & On & $C_5$ & 59.3 & 51.5 & 69.3 & 39.2 & 42.6 & 58.5 \\
E & On & $C_2$--$C_5$ & \textbf{59.8} & \textbf{52.4} & \textbf{70.5} & \textbf{39.7} & \textbf{43.3} & \textbf{59.2} \\
\bottomrule
\end{tabular}
\end{adjustbox}
\endgroup
\end{table*}

\begin{figure*}[!t]
    \centering
    \includegraphics[width=0.92\textwidth]{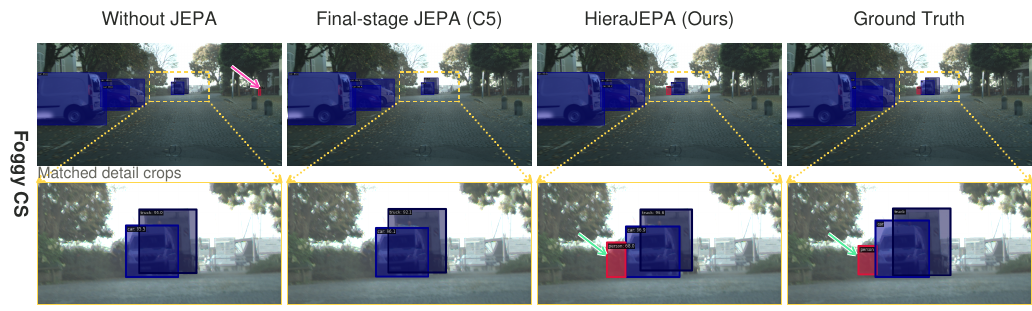}
    \caption{\textbf{Qualitative detection results on Foggy Cityscapes.} Columns show no JEPA, final-stage JEPA ($C_5$), HieraJEPA ($C_2$--$C_5$), and ground truth. Green arrows mark recovered objects and their ground-truth counterparts; magenta arrows mark false positives.}
    \label{fig:qualitative}
\end{figure*}

\subsection{Experimental Setup}
\paragraph{Datasets and adaptation settings.}
We evaluate HieraJEPA on three domain-adaptive object detection benchmarks constructed from Cityscapes~\cite{7780719}, Foggy Cityscapes~\cite{Sakaridis2017SemanticFS}, BDD100K~\cite{9156329}, and ACDC~\cite{Sakaridis_2021_ICCV}. Cityscapes $\to$ Foggy Cityscapes tests transfer from clear-weather urban scenes to synthetic fog. BDD100K Day $\to$ Night tests transfer across illumination conditions within the same dataset. Cityscapes $\to$ ACDC tests transfer to fog, nighttime, rain, and snow, each treated as a separate adaptation setting. For adaptation, training uses labeled source images and unlabeled target images. See the supplementary Dataset Details for data splits, sample counts, and fog-density settings.

\paragraph{Evaluation protocol.}
We report per-class average precision (AP) and mean AP (mAP) at an intersection-over-union (IoU) threshold of $0.5$, with all scores expressed as percentages. Cityscapes $\to$ Foggy Cityscapes includes the eight categories listed in Table~\ref{tab:cs2foggy}. For BDD100K Day $\to$ Night, our configuration uses 36,728 daytime training images, 27,971 nighttime training images, and 3,929 nighttime validation images. HieraJEPA mAP is computed over all ten categories, including train; Table~\ref{tab:d2n} displays per-class AP for the other nine categories.
The four ACDC conditions use separate adaptation runs. The supplementary Training Details provide the training schedules.

\paragraph{Reference models.}
Source-only and oracle models both use Faster R-CNN/ResNet-50. Labeler results evaluate the source-trained CO-DETR/DINOv3. See the supplementary Comparison Details.

\begin{table}[t]
\small

\centering
\caption{JEPA stages on CS$\to$Foggy CS. Checks denote supervised stages; mAP$_{50}$ (\%).}
\label{tab:hierarchical_settings}
\begingroup
\setlength{\tabcolsep}{4pt}\begin{tabular}{ccccc}
\toprule
$C_2$ & $C_3$ & $C_4$ & $C_5$ & mAP \\
\midrule
 & & & $\checkmark$ & 59.3 \\
 & & $\checkmark$ & $\checkmark$ & 59.5 \\
 & $\checkmark$ & $\checkmark$ & $\checkmark$ & 59.6 \\
$\checkmark$ & $\checkmark$ & $\checkmark$ & $\checkmark$ & \textbf{59.8} \\
\bottomrule
\end{tabular}
\endgroup

\end{table}

\subsection{Implementation Details}
We implement HieraJEPA in MMDetection~\cite{mmdetection}, using a Faster R-CNN/ResNet-50 student for comparison with widely used DAOD baselines and a CO-DETR labeler with a frozen DINOv3 ViT-H+ backbone. We use $r=0.8$ for CS$\to$Foggy CS and $r=0.6$ for BDD100K Day$\to$Night and CS$\to$ACDC. At inference, only the EMA detector is retained. See the supplementary Training Details.

\subsection{Results and Comparisons}
\label{subsec:res_and_comp}
\paragraph{Cityscapes $\to$ Foggy Cityscapes.}
HieraJEPA achieves $59.8\%$ mAP (Table~\ref{tab:cs2foggy}), matching PAGen~\cite{Du_2025_PAGen} and exceeding SLE-T with a DINOv2-L teacher~\cite{Zhang_2026_SLET} ($57.6\%$) and SEEN-DA~\cite{Li_2025_CVPR} ($57.5\%$). It improves over the source-only baseline by $12.7$ points, while approaching the supervised oracle ($62.2\%$).

\paragraph{BDD100K Day $\to$ Night.}
On the 3,929-image nighttime validation split (Table~\ref{tab:d2n}), HieraJEPA achieves a ten-class mAP of $52.4\%$, improving over the source-only baseline by $6.7$ points. The supervised oracle achieves $58.0\%$.

\paragraph{Cityscapes $\to$ ACDC.}
HieraJEPA improves over the source-only baseline in all four conditions by $2.8$--$5.6$ points and scores highest among the compared methods in fog, night and snow (Table~\ref{tab:cs2acdc}). The remaining gap to the supervised oracle is smallest in fog ($1.0$ point) and largest at night ($8.8$ points). Across the six settings that PAGen also reports, HieraJEPA scores higher in four (BDD100K and ACDC fog, night and snow), ties on Foggy Cityscapes, and trails only in ACDC rain, by $0.3$ points.

\paragraph{Qualitative results.}
Figure~\ref{fig:qualitative} compares the variants without JEPA, with final-stage JEPA at $C_5$, and with hierarchical JEPA at $C_2$--$C_5$, corresponding to rows C--E in Table~\ref{tab:component_ablation}. In the Foggy Cityscapes example, final-stage JEPA removes a false positive, while HieraJEPA additionally detects an object missed by both comparison variants. Additional BDD100K Night results are provided in the supplementary material (\emph{Additional Qualitative Results}). These differences illustrate complementary improvements in recall and precision. All predictions are displayed at a confidence threshold of $0.6$.

\subsection{Ablation Studies}
\label{sec:ablations}

\paragraph{Contribution of hierarchical JEPA.}
Table~\ref{tab:component_ablation} varies sparse consistency and JEPA supervision, retaining source and fixed-labeler supervision throughout. Without sparse consistency (A versus B), JEPA improves all settings by $0.2$--$1.2$ points. With the same sparse detection path retained (C versus E), hierarchical JEPA improves all settings by $1.0$--$1.7$ points. Across all settings, the average gains are approximately 0.8 points for sparse consistency, 0.7 for hierarchical JEPA, and 2.2 for their combination (Figure~\ref{fig:teaser}). Relative to the same pseudo-label baseline, the combined gain exceeds the sum of the gains obtained by enabling each objective separately, indicating an empirical synergy between sparse consistency and hierarchical latent prediction. Motivated by final-stage latent prediction in CNN-JEPA~\cite{Kalapos_2024_CNNJEPA}, row D applies JEPA only at $C_5$. Rows D and E retain the same detection supervision, sparse context branch, and detection connection, differing in whether JEPA supervises $C_5$ alone or $C_2$--$C_5$. This extension (D versus E) yields a further $0.5$--$1.2$ points across all settings, consistent with a benefit of hierarchical supervision beyond a final-stage objective. Object detection requires both semantic discrimination and spatial localization. While final-stage JEPA directly supervises the deepest representation, extending JEPA to $C_2$--$C_5$ also constrains higher-resolution features. The gains suggest that predictive supervision across these complementary spatial scales benefits adaptation.

\begin{table}[t]
\centering
\small
\setlength{\tabcolsep}{4pt}
\begin{tabular}{lcc}
\toprule
Representation objective & Final-stage & Hierarchical \\
\midrule
Unmasked alignment & 68.9 & 69.4 \\
Masked prediction (JEPA) & 69.3 & \textbf{70.5} \\
\bottomrule
\end{tabular}
\caption{Masked prediction versus unmasked alignment on Cityscapes $\to$ ACDC Fog. Scores are mAP$_{50}$ (\%).}
\label{tab:unmasked_alignment}
\end{table}

\paragraph{Masked prediction versus unmasked alignment.}
To distinguish hierarchical supervision from masked prediction, we retain the masked context-backbone path for sparse detection consistency at a masking ratio of 0.6. For unmasked alignment, the same predictors operate on student-backbone features from unmasked inputs, with the representation loss computed at all spatial locations. Teacher targets, normalization, loss weights, and other training settings remain unchanged. As shown in Table~\ref{tab:unmasked_alignment}, masked prediction outperforms unmasked alignment under both supervision settings, yielding 0.4 points higher mAP with final-stage supervision and 1.1 points higher mAP with hierarchical supervision. Extending supervision from $C_5$ to $C_2$--$C_5$ benefits both objectives, yielding gains of 0.5 points for unmasked alignment and 1.2 points for JEPA. These results suggest that hierarchical supervision is particularly beneficial for masked prediction, supporting the complementarity of prediction under missing context and multi-stage supervision.

\paragraph{Different hierarchical settings.}
Table~\ref{tab:hierarchical_settings} varies the backbone stages supervised by the JEPA objective. Starting with $C_5$ alone, progressively including $C_4$, $C_3$, and $C_2$ increases mAP from $59.3\%$ to $59.5\%$, $59.6\%$, and $59.8\%$, respectively. This monotonic trend, $0.5$ points in total, is consistent with a benefit from predicting beyond the deepest stage.

\paragraph{Stage-wise loss weights.}
With summed stage weights matched, hierarchical prediction achieves 59.8 mAP versus 59.2 for $C_5$-only prediction; the full ablation is in the supplementary material.

\paragraph{Additional analyses.}
The supplementary material reports mask-ratio sensitivity and training-efficiency measurements.
\section{Conclusion}
\label{sec:conclusion}

We introduced HieraJEPA, a hierarchical predictive architecture that complements object-level supervision during domain adaptation. A shared sparse context backbone supports teacher-guided detection and stage-wise prediction of EMA features. Ablations show gains from JEPA with and without sparse consistency, while all auxiliary modules are discarded at inference. While we evaluate HieraJEPA using Faster R-CNN with a ResNet-50 backbone, future work will explore hierarchical latent prediction with other backbones and detector architectures, as well as in domain adaptation tasks beyond object detection, such as semantic segmentation.

\FloatBarrier
\section*{Supplementary Material}
\begingroup
\setcounter{section}{0}
\setcounter{table}{0}
\setcounter{figure}{0}
\renewcommand{\thesection}{S\arabic{section}}
\renewcommand{\thetable}{S\arabic{table}}
\renewcommand{\thefigure}{S\arabic{figure}}
\renewcommand{\theHsection}{supp.\arabic{section}}
\renewcommand{\theHtable}{supp.\arabic{table}}
\renewcommand{\theHfigure}{supp.\arabic{figure}}

\section{Dataset Details}
\label{sec:sup-ds}
We employ the following datasets in our experiments.
\begin{itemize}
    \item \textbf{ACDC~\cite{Sakaridis_2021_ICCV}} is a real-world autonomous driving dataset covering four adverse weather conditions: fog, night, rain, and snow. Its object detection annotations are consistent with Cityscapes~\cite{7780719}. Each weather condition includes $400$ training images and $100$ validation images (except for night, which has $106$ validation images). Following prior work~\cite{Lavoie_2025_CVPR}, we train and evaluate our models separately on each of the four weather splits.
    \item \textbf{Cityscapes (CS)~\cite{7780719}} is a real-world autonomous driving dataset comprising $2,975$ training images and $500$ validation images for $8$ classes.
    \item \textbf{Foggy Cityscapes~\cite{Sakaridis2017SemanticFS}} is a synthetic dataset derived from Cityscapes that simulates fog at three intensity levels ($0.005$, $0.01$, $0.02$). Its annotations are inherited from Cityscapes. The dataset contains $8,925$ images for training and $1,500$ for validation. Following prior work~\cite{Lavoie_2025_CVPR, Li_2025_CVPR}, we use the full dataset in our experiments.
    \item \textbf{BDD100K~\cite{9156329}} is a real-world autonomous driving dataset with annotations for $10$ classes. Following the split reported in DeT~\cite{Cui_2025_ICCV}, we use the day and night training splits, which contain $36,728$ and $27,971$ images, respectively, and the night validation split, which contains $3,929$ images.
\end{itemize}

\section{Comparison Details}
\label{sec:supp_comparison}
\paragraph{Compared methods.}
We compare with feature-alignment and teacher--student DAOD methods, including DA-Faster~\cite{Chen_2018_CVPR}, AT~\cite{li2022cross}, and PT~\cite{pmlr-v162-chen22b}; masked consistency methods MIC~\cite{10203852} and SOCCER~\cite{cui2024stochastic}; and pretrained-model-assisted methods DA-Pro~\cite{NEURIPS2023_0d18ab3b}, DINO Teacher~\cite{Lavoie_2025_CVPR}, and ETS~\cite{Cui_2026_CVPR}. Day-to-night comparisons also include DeT~\cite{Cui_2025_ICCV}. We also compare with the pretrained-model-assisted methods SEEN-DA~\cite{Li_2025_CVPR} and SLE-T~\cite{Zhang_2026_SLET}, and with PAGen~\cite{Du_2025_PAGen}, which adapts image style in the frequency domain. Tables~1--3 in the main paper list the full comparisons and result sources.

\paragraph{Reference models.}
Tables~1--3 in the main paper include a source-only baseline trained on labeled source images and a supervised oracle trained on labeled source and target images. Both use the Faster R-CNN/ResNet-50 detector. The oracle provides a fully supervised reference for this student architecture. Labeler results directly evaluate the source-trained CO-DETR/DINOv3 on each target domain.

\paragraph{Gains beyond fixed-labeler supervision.}
With the fixed labeler and student architecture held constant across the component ablation, HieraJEPA improves over the fixed-labeler baseline (Table~4, row~A) by 1.4--3.0 mAP$_{50}$ points across all six adaptation settings, indicating that sparse consistency and hierarchical latent prediction contribute beyond strong fixed-labeler supervision.

\section{Training Details}
\label{sec:sup-hp}
\paragraph{Initialization and teacher updates.}
We implement HieraJEPA in MMDetection~\cite{mmdetection}. We initialize the labeler from a COCO-pretrained CO-DETR~\cite{zong2023detrs,Lin2014MicrosoftCC}, replace its backbone with a pretrained DINOv3 ViT-H+~\cite{simeoni2025dinov3} backbone (the same variant used by ETS~\cite{Cui_2026_CVPR}), and train the remaining components on source-domain annotations while keeping DINOv3 frozen. The student is a COCO-pretrained Faster R-CNN~\cite{NIPS2015_14bfa6bb} with a ResNet-50~\cite{He_2016_CVPR} backbone, subsequently trained on the source domain. We then copy the complete source-trained student to initialize the exponential moving average (EMA) teacher before domain-adaptive object detection (DAOD) training. During adaptation, the student is optimized by gradient descent, the teacher follows it through EMA, and the entire independent labeler remains fixed. Its target pseudo-labels are generated offline before adaptation, whereas the EMA teacher generates detection and feature targets during adaptation. The teacher backbone serves as the JEPA target encoder.

\paragraph{Predictor architecture.}
The context backbone shares the student backbone parameters and predicts features at stages $C_2$--$C_5$, with strides $(4,8,16,32)$ and channel dimensions $(256,512,1024,2048)$. Each prediction head $q_\ell$ contains a three-layer standard convolutional predictor with kernel sizes $1\times1$, $3\times3$, and $1\times1$, a hidden width of $d_\ell/4$, and GroupNorm and GELU after its first two layers. At stages $C_2$--$C_4$, this predictor is preceded by a channel-preserving $3\times3$ standard convolution; at $C_5$, the densified features enter the predictor directly.

\paragraph{Augmentation and masking.}
Following the weak--strong augmentation strategy of Adaptive Teacher~\cite{li2022cross}, strong target augmentation combines color jitter, grayscale conversion, Gaussian blur, and random erasing. These perturbations encourage robustness to appearance changes while preserving spatial correspondence for pseudo-label supervision and feature prediction. Using patch-wise masking inspired by SparK~\cite{Tian_2023_SparK}, we sample the visibility mask on the $C_5$-resolution grid and expand it by repeat-interleave. Since $C_5$ has an input stride of 32 in ResNet-50, each grid position corresponds to a $32\times32$-pixel block in the preprocessed input image. We use a masking ratio of $r=0.8$ for Cityscapes $\to$ Foggy Cityscapes and $r=0.6$ for BDD100K Day $\to$ Night and Cityscapes $\to$ ACDC.

\paragraph{Loss weights and pseudo-labels.}
We use stage weights $(w_2,w_3,w_4,w_5)=(0.7,0.8,0.9,1.0)$ as a mild preference for deeper, more semantic representations, while retaining supervision of shallower spatial detail needed for localization. This heuristic is motivated by JEPA's emphasis on semantic representation learning~\cite{Assran_2023_CVPR}. We set the pseudo-label confidence threshold to $\tau=0.6$ to retain broader coverage from the high-capacity labeler and avoid concentrating target detection supervision on only the easiest, highest-confidence instances. The target detection loss weight is $\lambda_{\mathrm{unsup}}=0.1$, the EMA decay is $\mu=0.9996$, and the overall JEPA loss weight is $\lambda_{\mathrm{JEPA}}=1$. The EMA teacher independently filters its detections at $\tau_{\mathrm{EMA}}=0.6$. The sparse consistency loss uses $\lambda_{\mathrm{sparse}}=1$ and receives densified context features before the JEPA predictors. Its gradients update the shared backbone and densification layers, while the JEPA predictors are updated only by the latent objective. At evaluation, we use the EMA-updated Faster R-CNN detector; the frozen CO-DETR labeler and auxiliary prediction heads are not used.
\paragraph{Optimization.}
We use AdamW with an initial learning rate of $10^{-4}$, weight decay $10^{-4}$, a backbone learning-rate multiplier of $0.1$, and gradient clipping at an $\ell_2$ norm of $0.1$. The iteration-based MultiStepLR scheduler reduces the learning rate by a factor of $0.1$ after 11 reference epochs (44,484, 2,321, and 8,184 iterations for BDD100K, ACDC, and Foggy Cityscapes, respectively), without linear warmup.

\paragraph{Training duration.}
All adaptation experiments use eight GPUs with a batch size of 2 images per GPU, yielding a total batch size of 16. Training lasts 80,880 iterations on BDD100K Day $\to$ Night, 4,220 iterations for each Cityscapes $\to$ ACDC condition, and 14,880 iterations on Cityscapes $\to$ Foggy Cityscapes. Each schedule comprises 20 reference epochs. A reference epoch corresponds to the single-GPU iteration budget per epoch divided by eight and rounded up, yielding 4,044, 211, and 744 iterations for BDD100K, ACDC, and Foggy Cityscapes, respectively.

\paragraph{Training-efficiency measurement.}
We measure configurations C--E on BDD100K Day $\to$ Night using eight NVIDIA H100 80GB GPUs, a masking ratio of 0.6, and two images per GPU (one source and one target), for a global batch size of 16. Each measurement run lasts 4,044 iterations, equivalent to one reference epoch. We discard the first 200 iterations and average the 76 logged 50-iteration timing windows covering iterations 201--4000. Throughput is the global batch size divided by the mean iteration time; each source and target image is counted once, irrespective of the number of branches that process it. GPU memory is the maximum logged allocated-memory peak over the same interval, converted to GiB. End-of-run validation is excluded. These are single-run efficiency measurements; the reported detection scores are obtained from the full training schedules.

\section{Stage-Weight Ablation}
\label{sec:supp_stage_weights}
\begin{table}[t]
\centering
\small
\caption{Stage-weight allocation on CS$\to$Foggy CS. Weights are ordered from $C_2$ to $C_5$: uniform $(0.85,0.85,0.85,0.85)$, decreasing $(1.0,0.9,0.8,0.7)$, final-stage ($C_5$) $(0,0,0,3.4)$, and increasing $(0.7,0.8,0.9,1.0)$. All settings have a total coefficient of 3.4.}
\label{tab:stage_weights}
\begin{tabular}{lc}
\toprule
Weight allocation & mAP$_{50}$ (\%) \\
\midrule
Uniform & 59.3 \\
Decreasing & 59.3 \\
Final-stage & 59.2 \\
Increasing (Ours) & \textbf{59.8} \\
\bottomrule
\end{tabular}
\end{table}

\paragraph{Stage-wise loss weights.}
Table~\ref{tab:stage_weights} compares stage-weight allocations with the total coefficient fixed at 3.4. Increasing weights toward deeper stages achieves 59.8 mAP, outperforming uniform and decreasing allocations by 0.5 points. Concentrating the entire coefficient on $C_5$ yields 59.2 mAP, suggesting that the improvement is not explained solely by a larger $C_5$ loss coefficient.

\section{Mask-Ratio Analysis}
\label{sec:supp_mask_ratio}
\begin{figure}[t]
\centering
\includegraphics[width=\linewidth]{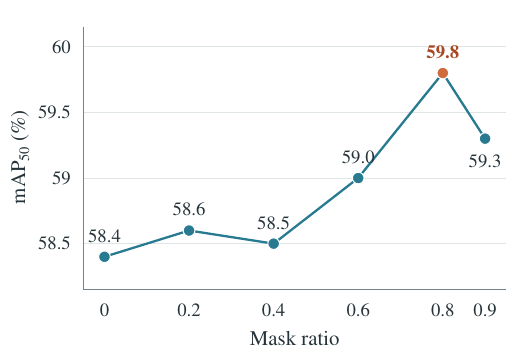}
\caption{Mask-ratio ablation of HieraJEPA on CS$\to$Foggy CS. The best tested setting is highlighted.}
\label{fig:mask_ratio}
\end{figure}

\paragraph{Mask ratio.}
Figure~\ref{fig:mask_ratio} evaluates the masking ratio $r$. Unlike the unmasked alignment settings in the main paper, this experiment varies the shared masked input to the context backbone used for both sparse detection consistency and JEPA prediction. A ratio of $0.8$ yields the best result among the tested settings, reaching $59.8\%$ mAP, compared with $59.0\%$ at $r=0.6$ and $58.4\%$ at $r=0$. Increasing the masking ratio from $0.8$ to $0.9$ reduces mAP from $59.8\%$ to $59.3\%$, suggesting that excessive masking removes context useful for prediction. At $r=0$, the context input is unmasked and the masked latent loss is zero, while EMA-guided detection consistency remains active.

\section{Training Efficiency}
\label{sec:supp_efficiency}
\begin{table}[t]
\centering
\small
\setlength{\tabcolsep}{4pt}
\caption{Training efficiency on BDD100K Day$\to$Night. Memory denotes the maximum recorded GPU allocation in the measurement interval.}
\label{tab:training_efficiency}
\begin{tabular}{lcc}
\toprule
Configuration & Throughput & GPU memory \\
 & (images/s) $\uparrow$ & (GiB) $\downarrow$ \\
\midrule
Without JEPA (C) & 12.79 & 11.75 \\
Final-stage JEPA (D) & 12.75 & 11.78 \\
HieraJEPA (E) & 12.56 & 12.50 \\
\bottomrule
\end{tabular}

\end{table}

\paragraph{Training efficiency.}
Table~\ref{tab:training_efficiency} compares configurations C--E in the main-paper component ablation. HieraJEPA maintains similar throughput to final-stage JEPA (12.56 vs.\ 12.75 images/s), with an additional 0.72 GiB of recorded peak GPU memory, while improving mAP from 51.5 to 52.4 on BDD100K Day$\to$Night. The measurement protocol is described in Sec.~\ref{sec:sup-hp} (\emph{Training-efficiency measurement}).

\section{Inference Cost}
\label{sec:supp_inference_cost}
\begin{table}[t]
\centering
\small
\setlength{\tabcolsep}{3pt}
\caption{Inference cost of the labeler and EMA detector. Throughput is reported as the mean $\pm$ standard deviation over three timing repeats.}
\label{tab:inference_cost}
\begin{tabular}{lrrr}
\toprule
Detector & Params & Inference throughput & Peak memory \\
 & (M) $\downarrow$ & (FPS) $\uparrow$ & (GiB) $\downarrow$ \\
\midrule
Labeler & 870.83 & $0.806\pm0.002$ & 6.07 \\
EMA detector & 41.38 & $10.468\pm0.154$ & 0.86 \\
\bottomrule
\end{tabular}

\end{table}

\paragraph{Measurement protocol.}
We measure both detectors on one NVIDIA H100 80GB GPU using FP32 with TF32 disabled, a batch size of 1, and $1024\times2048$ inputs. Each of the three timing repeats uses the same 200 images and follows 30 warmup iterations. Timing includes device transfer, normalization, padding, and post-processing, but excludes image I/O and resizing. Memory denotes peak PyTorch-allocated GPU memory in the final timing repeat. Parameter counts include frozen weights and exclude unused auxiliary heads.

Table~\ref{tab:inference_cost} motivates the separation between the high-capacity CO-DETR/DINOv3 labeler and the deployed EMA detector. The labeler provides pseudo-labels during training, whereas deployment retains only the EMA-updated Faster R-CNN/ResNet-50 detector. This separation allows adaptation to benefit from strong supervision while reducing the deployed parameter count by 95.2\% and achieving approximately 13 times the inference throughput of the labeler.

\section{Additional Qualitative Results}
\label{sec:supp_qualitative}
Figure~\ref{fig:supp_qualitative_bdd} complements the main-paper Foggy Cityscapes comparison with BDD100K Night results. Final-stage JEPA recovers two missed objects, while HieraJEPA additionally removes two false positives. Predictions are displayed at a confidence threshold of $0.6$.

\begin{figure*}[!t]
    \centering
    \includegraphics[width=0.92\textwidth]{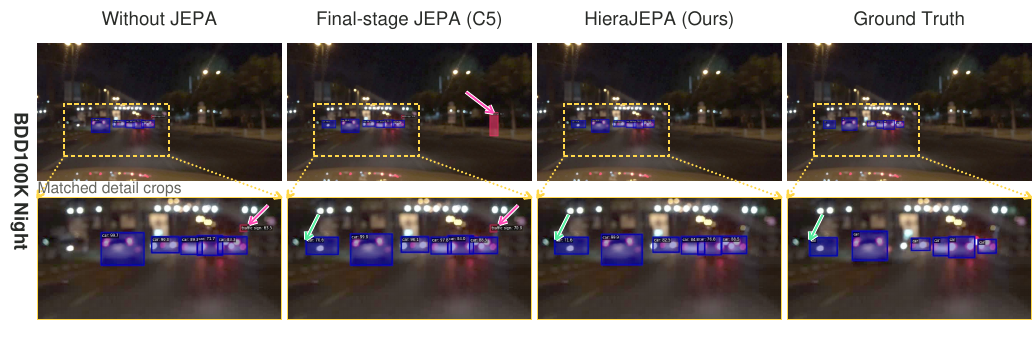}
    \caption{\textbf{Qualitative detection results on BDD100K Night.} Columns show no JEPA, final-stage JEPA ($C_5$), HieraJEPA ($C_2$--$C_5$), and ground truth. Green arrows mark recovered objects and their ground-truth counterparts; magenta arrows mark false positives. All panels use the same display-only gamma correction.}
    \label{fig:supp_qualitative_bdd}
\end{figure*}

\FloatBarrier
\endgroup

\section*{LLM Usage Statement}
OpenAI ChatGPT, OpenAI Codex, and Anthropic Claude were used to assist with manuscript drafting and revision, literature search, implementation and debugging, experimental analysis, and figure preparation. The authors are responsible for verifying the resulting text, citations, code, figures, and scientific claims.

{
    \small
    \bibliographystyle{ieeenat_fullname}
    \bibliography{main}
}

\end{document}